\pdfoutput=1

\documentclass[letterpaper,10pt,conference]{ieeeconf}

\IEEEoverridecommandlockouts
\usepackage{amsmath}
\usepackage{amssymb}
\usepackage{graphicx}
\usepackage{booktabs}
\usepackage{cite}
\usepackage{microtype}

\usepackage{stfloats}
\usepackage{flushend}

\usepackage{etoolbox}
\usepackage{capt-of}
\makeatletter
\apptocmd{\@maketitle}{%
  \vspace{0.3em}%
  \begin{minipage}{\textwidth}
    \centering
    \includegraphics[width=\textwidth]{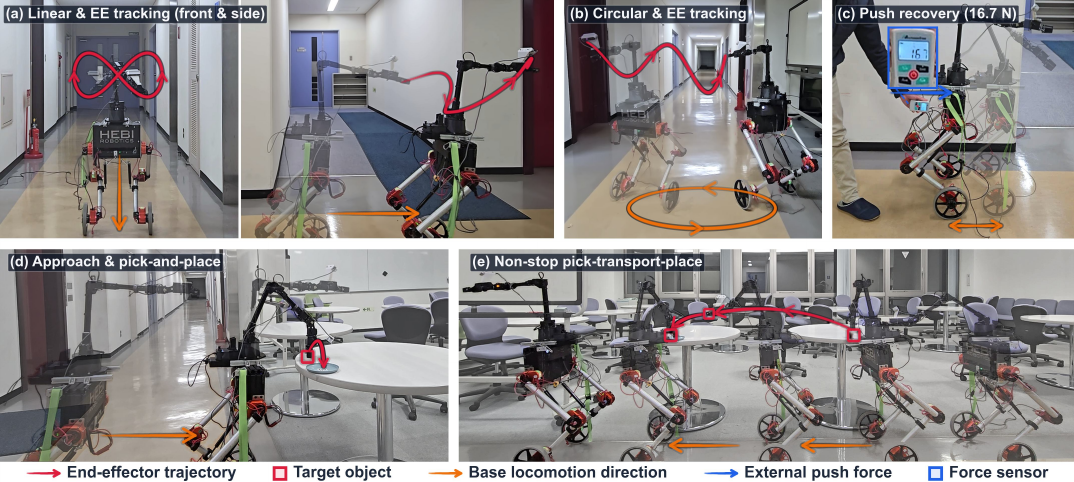}
    \vspace{-1.0em}
    \captionof{figure}{Real-world loco-manipulation tasks performed zero-shot on IGOR using Counterfactual Residual Learning. (a) Linear locomotion with figure-eight end-effector (EE) tracking (front and side views). (b) Circular turning with EE tracking. (c) $16.7\,\mathrm{N}$ peak push recovery. (d) Approach and cube pick-and-place. (e) Non-stop cube pick-transport-place.}
    \label{fig:hardware_tasks}
  \end{minipage}
  \vspace{0.2em}%
}{}{}
\makeatother

\title{\LARGE \bf
Counterfactual Residual Learning for Arm-Induced Dynamic Coupling in Wheeled Bipedal Robots
}

\author{Runze Zheng, Wei Zhu, and Mitsuhiro Hayashibe%
\thanks{This work has been submitted to the IEEE for possible publication. Copyright may be transferred without notice, after which this version may no longer be accessible.}%
\thanks{The authors are with the Department of Robotics, Graduate School of Engineering, Tohoku University, Sendai 980-8579, Japan (e-mail: zheng.runze.t1@dc.tohoku.ac.jp).}%
}

\AtBeginDocument{%
  \setlength{\abovedisplayskip}{6pt plus 1.5pt minus 1.5pt}%
  \setlength{\belowdisplayskip}{6pt plus 1.5pt minus 1.5pt}%
  \setlength{\abovedisplayshortskip}{3pt plus 1pt minus 1pt}%
  \setlength{\belowdisplayshortskip}{3pt plus 1pt minus 1pt}%
}

\begin{document}

\maketitle
\setcounter{figure}{1}
\thispagestyle{empty}
\pagestyle{empty}

\begin{abstract}
Wheeled bipedal robots enable more agile and efficient loco-manipulation than purely legged robots. However, due to their inherently unstable dynamics, arm-induced dynamic coupling readily degrades both locomotion tracking accuracy and body stability. We propose counterfactual residual learning (CRL), a hierarchical whole-body control framework that augments existing nominal locomotion and manipulation controllers instead of training a full control stack end to end. The learned residual policy compensates for arm-induced dynamic coupling solely through wheel-torque corrections, leaving prescribed arm and leg joint commands unchanged. Unlike conventional residual reinforcement learning driven by overall task-tracking errors, counterfactual training rewards the policy for aligning the closed-loop response of the arm-active robot with that of a matched arm-static reference replica under the same commands and nominal controller. This isolates arm-induced coupling from nominal tracking errors and reduces dependence on a specific nominal controller. Trained in the Genesis simulator and transferred zero-shot to an independent MuJoCo simulator, the policy reduces center-of-mass (CoM) velocity root-mean-square error (RMSE) by $85.3\%$ and world-frame end-effector RMSE by $58.9\%$ relative to a nominal model predictive controller across $36$ test cases. Reused with six unseen nominal controllers without retraining, it reduces CoM velocity RMSE by $79\%$--$87\%$ (mean $83.8\%$) relative to each controller alone. On a real IGOR robot, it reduces CoM velocity RMSE by $73\%$--$75\%$ across three loco-manipulation tasks.
\end{abstract}


\section{Introduction}

Wheeled bipedal robots combine the efficiency and agility of wheeled locomotion with the dexterity of robotic arms, making them well suited to loco-manipulation tasks~\cite{zhou2026agile,wang2024arm}. These tasks may require the base and arm to track independently specified motion commands simultaneously. However, these robots have inherently unstable dynamics and require active balance control~\cite{grasser2002joe,klemm2019ascento,klemm2020lqr,zhu2022rl}. Reaction forces and moments generated by arm motion, referred to as arm-induced dynamic coupling, can substantially degrade base locomotion accuracy and body stability~\cite{abeygunawardhana2010vibration}. Therefore, coordinating locomotion and manipulation while preserving their respective task requirements presents a key control challenge.

Existing whole-body control (WBC) methods based on model predictive control (MPC) or reinforcement learning (RL) maintain balance by modulating arm or leg motions, degrading end-effector (EE) accuracy. Residual RL can instead reuse well-validated nominal controllers, such as linear quadratic regulator (LQR) or MPC controllers, but its task-error rewards conflate arm-induced coupling with nominal tracking errors (Sec.~\mbox{\ref{sec:related}}).

To address these limitations, we propose a hierarchical WBC framework based on counterfactual residual learning (CRL) for wheeled bipedal robots. During training, CRL pairs an arm-active main replica with a matched arm-static reference replica under identical initial states, commands, and nominal controllers. Inspired by counterfactual baselines in multi-agent credit assignment~\cite{foerster2018coma} and by difference rewards~\cite{wolpert2001coin}, CRL realizes the counterfactual baseline via the matched arm-static reference replica embedded directly in the step reward. By aligning the closed-loop lower-body response with this arm-static reference rather than with raw task commands, CRL avoids absorbing nominal tracking errors and focuses policy learning specifically on arm-induced dynamic coupling, yielding a cleaner learning signal while preserving nominal behavior. Conditioned on an explicit nominal controller descriptor, a single frozen policy can be reused across unseen nominal controllers without retraining. Retaining the nominal controller also eases sim-to-real transfer: the same frozen policy runs zero-shot on hardware (Fig.~\ref{fig:hardware_tasks}).

The main contributions of this paper are threefold:

\begin{itemize}
\item We propose a hierarchical WBC framework that augments existing nominal controllers rather than designing or training a whole-body controller from scratch. Compensating for arm-induced dynamic coupling solely through learned residual wheel torques, it dedicates the arm and legs exclusively to their prescribed tasks, preserving EE accuracy and reducing undesirable body oscillations while tracking base velocity commands.

\item  In contrast to conventional task-reward residual learning, which depends on a specific nominal controller and conflates nominal tracking errors with coupling effects, we introduce CRL to focus specifically on arm-induced dynamic coupling. This formulation provides a cleaner learning signal for compensation, mitigates nominal-residual conflict while preserving nominal performance, and enables the policy to be reused with unseen nominal controllers without retraining.

\item Zero-shot evaluations from the Genesis simulator to an independent MuJoCo simulator show that CRL outperforms nominal MPC and whole-body RL in locomotion tracking, balance stability, EE accuracy, and actuation smoothness; outperforms task-reward residual learning even on commanded-velocity tracking; and can be reused zero-shot with MPC controllers with unseen cost weights and with unseen LQR controllers. Hardware experiments on IGOR further confirm the framework's practical effectiveness across real-world loco-manipulation tasks.

\end{itemize}

\section{Related Work}
\label{sec:related}

\subsection{Whole-Body Loco-Manipulation Control}
\label{sec:related_wbc}
Existing loco-manipulation approaches coordinate base and arm motions primarily through model-based whole-body optimization or unified policy learning. Among model-based methods, hierarchical optimization combining MPC and whole-body control allocates wheel-leg torques for balance~\cite{wang2025enhanced}, yet high-degree-of-freedom (DoF), strongly nonlinear whole-body dynamics make whole-body MPC difficult to solve in real time. To ease computation, Guo et al.~\cite{guo2026hierarchical} combine arm-torso interaction force feedforward with a hierarchical controller using QP-based wheel-leg force allocation, and reaction-torque observers have been used to suppress arm-induced vibrations in a two-wheel mobile manipulator~\cite{abeygunawardhana2010vibration}; however, such model-based schemes rely on simplified models that often neglect turning-induced nonlinearities and remain sensitive to modeling errors. Among learning-based methods, Wang et al.~\cite{wang2024arm} use arm-constrained RL with curriculum learning to jointly control the wheeled legs and arm, and Zhou et al.~\cite{zhou2026agile} integrate external force estimation with a unified whole-body RL policy for contact-rich tasks. While these methods achieve whole-body coordination, they continuously modulate arm or leg motions to maintain balance: altering arm motions degrades EE accuracy and adjusting leg motions can induce undesirable base oscillations.

\subsection{Residual Reinforcement Learning}
\label{sec:related_rrl}
In practice, many well-validated, high-performance controllers already exist independently for both multi-DoF robotic manipulators and wheeled bipedal robots, such as mature trajectory-tracking controllers for manipulators and LQR or MPC controllers for wheeled bipedal locomotion~\cite{klemm2020lqr,yu2023modeling}. However, directly combining these controllers is insufficient when arm motion introduces strong dynamic coupling into the base. Residual RL offers a natural way to bridge this gap by superposing a learned residual policy onto a nominal controller, compensating for unmodeled dynamics and disturbances without training a complete controller from scratch~\cite{johannink2019residual,silver2018residual}. Recently, this paradigm has also been applied to loco-manipulation to augment model-based WBC or pretrained base policies~\cite{cheng2025rambo,zhao2025resmimic,gong2026hiremoma}. Nevertheless, conventional task-reward residual learning driven by overall task errors does not separate arm-induced dynamic coupling from the nominal controller's own tracking errors. This mixed objective confounds the learning signal, can encourage the residual policy to override the nominal controller's validated behavior, and tends to tie the learned policy to a specific nominal controller. As a result, the policy is difficult to reuse with unseen nominal controllers without retraining while preserving their nominal performance.

\section{Modeling and Problem Formulation}

This section establishes the whole-body kinematics for loco-manipulation (Sec.~\ref{sec:kinematics}), decomposes the lower-body dynamics to isolate arm-induced dynamic coupling (Sec.~\ref{sec:dynamics}), and formulates the wheel-only residual compensation problem (Sec.~\ref{sec:problem}).

\subsection{Kinematics for Loco-Manipulation}
\label{sec:kinematics}
For a wheeled bipedal robot, let
$\boldsymbol{q}=[\boldsymbol{q}_{\mathrm{L}}^\top,
\boldsymbol{q}_{\mathrm{A}}^\top]^\top$
denote the whole-body generalized coordinates, where
$\boldsymbol{q}_{\mathrm{L}}=[p,\psi,\theta]^\top$
describes the lower-body state ($p$ is the scalar longitudinal travel
distance with $\dot{p}=v$, and $\psi$ and $\theta$ are the yaw and
pitch angles, respectively) and $\boldsymbol{q}_{\mathrm{A}}$ contains
the relative arm joint angles. With a fixed leg configuration and
negligible roll, the EE pose in the world frame is
\begin{equation}
\label{eq:whole_body_kinematics}
{}^{\mathrm{W}}\boldsymbol{T}_{\mathrm{E}}(t)
=
\underbrace{
\begin{bmatrix}
\boldsymbol{R}_{z}(\psi(t))\boldsymbol{R}_{y}(\theta(t))
& \boldsymbol{r}_{\mathrm{B}}(t) \\
\boldsymbol{0}^{\top} & 1
\end{bmatrix}
}_{{}^{\mathrm{W}}\boldsymbol{T}_{\mathrm{B}}(t)}
{}^{\mathrm{B}}\boldsymbol{T}_{\mathrm{E}}(\boldsymbol{q}_{\mathrm{A}}(t)),
\end{equation}
where $\mathrm{W}$, $\mathrm{B}$, and $\mathrm{E}$ denote the world,
body, and EE frames, respectively, and
${}^{\mathrm{B}}\boldsymbol{T}_{\mathrm{E}}$ describes the
EE pose relative to the body frame, incorporating the fixed
arm-mounting offset. Under the fixed-leg contact and no-slip rolling
constraints, the world position of the body-frame origin
$\boldsymbol{r}_{\mathrm{B}}(t)=[x(t),y(t),z(t)]^\top$
is computed from $\boldsymbol{q}_{\mathrm{L}}$ by integrating
$\dot{x}=\dot{p}\cos\psi$ and $\dot{y}=\dot{p}\sin\psi$.

Loco-manipulation requires simultaneously tracking desired base and EE trajectories in the world frame while maintaining upright balance
\begin{equation}
\label{eq:simultaneous_tracking}
{}^{\mathrm{W}}\boldsymbol{\xi}_{\mathrm{B}}(t)
\rightarrow
{}^{\mathrm{W}}\boldsymbol{\xi}_{\mathrm{B},\mathrm{d}}(t),
\qquad
{}^{\mathrm{W}}\boldsymbol{\xi}_{\mathrm{E}}(t)
\rightarrow
{}^{\mathrm{W}}\boldsymbol{\xi}_{\mathrm{E},\mathrm{d}}(t),
\end{equation}
where ${}^{\mathrm{W}}\boldsymbol{\xi}_{\mathrm{B}}=[x,y,\psi]^\top$
is the planar base pose and
${}^{\mathrm{W}}\boldsymbol{\xi}_{\mathrm{E}}
=[x_{\mathrm{E}},y_{\mathrm{E}},z_{\mathrm{E}},
\boldsymbol{\phi}_{\mathrm{E}}^\top]^\top$,
extracted from ${}^{\mathrm{W}}\boldsymbol{T}_{\mathrm{E}}$,
consists of the world-frame EE position and task-specified feasible orientation coordinates (e.g., gripper pitch and yaw for grasping, or omitted for position-only tracking). These trajectories are specified independently, subject to kinematic feasibility, so manipulation proceeds without interrupting locomotion.

Assuming that the desired trajectory
satisfies the nonholonomic rolling constraint, the forward-velocity and yaw-rate commands at control instant $t_k$ are
\begin{equation}
\label{eq:base_commands}
\begin{aligned}
v_{\mathrm{cmd},k}
&=
\dot{x}_{\mathrm{d}}(t_k)\cos\psi_{\mathrm{d}}(t_k)
+
\dot{y}_{\mathrm{d}}(t_k)\sin\psi_{\mathrm{d}}(t_k), \\
\omega_{\mathrm{cmd},k}
&=
\dot{\psi}_{\mathrm{d}}(t_k).
\end{aligned}
\end{equation}
From the measured base state at $t_k$ and these commands, the
one-step-ahead base pose at $t_{k+1}=t_k+\Delta t$, denoted
${}^{\mathrm{W}}\widehat{\boldsymbol{T}}_{\mathrm{B},k+1\mid k}$,
is predicted incrementally by projecting the longitudinal displacement
$\Delta p_k = v_{\mathrm{cmd},k}\Delta t$ onto the current heading
and updating the yaw by $\omega_{\mathrm{cmd},k}\Delta t$. The arm
joint-position command is then obtained by expressing the desired
EE target at $t_{k+1}$ in the predicted body frame:
\begin{equation}
\label{eq:arm_command}
\boldsymbol{q}_{\mathrm{A},\mathrm{cmd},k}
=
\operatorname{IK}_{\mathrm{A}}
\left(
\left[
{}^{\mathrm{W}}\widehat{\boldsymbol{T}}_{\mathrm{B},k+1\mid k}
\right]^{-1}
{}^{\mathrm{W}}\boldsymbol{T}_{\mathrm{E},\mathrm{d}}(t_{k+1})
\right),
\end{equation}
where $\operatorname{IK}_{\mathrm{A}}$ selects a feasible
inverse-kinematics solution (for the task-specified position and
orientation target) that maintains continuity with the preceding joint
command. Both the base and arm commands are issued at $t_k$, and the
arm servo tracks $\boldsymbol{q}_{\mathrm{A},\mathrm{cmd},k}$ over
the following control interval $[t_k, t_{k+1}]$.

Equation~\eqref{eq:whole_body_kinematics} shows that world-frame
EE tracking depends on both arm tracking and base motion.
Any discrepancy between the predicted and actual base poses therefore
introduces world-frame EE error even when the arm accurately
tracks its joint command.

\subsection{Dynamics Decomposition}
\label{sec:dynamics}
With the leg joints held at a constant stance under no-slip rolling and
negligible-roll constraints, projecting the whole-body Lagrangian
dynamics onto the admissible velocity space
$\dot{\boldsymbol{q}}=[\dot{\boldsymbol{q}}_{\mathrm{L}}^\top,
\dot{\boldsymbol{q}}_{\mathrm{A}}^\top]^\top$
(with $\dot{\boldsymbol{q}}_{\mathrm{L}}=[v,\omega,\dot{\theta}]^\top$)
eliminates the constraint forces and stance-holding leg torques,
yielding the reduced equations of motion
\begin{equation}
\label{eq:whole_body_dynamics}
\boldsymbol{M}(\boldsymbol{q})\ddot{\boldsymbol{q}}
+
\boldsymbol{C}(\boldsymbol{q},\dot{\boldsymbol{q}})\dot{\boldsymbol{q}}
+
\boldsymbol{g}(\boldsymbol{q})
=
\boldsymbol{B}\boldsymbol{\tau},
\end{equation}
where $\boldsymbol{M}$, $\boldsymbol{C}$, and $\boldsymbol{g}$ denote the reduced inertia matrix, Coriolis and centrifugal matrix, and generalized gravity vector, respectively, and $\boldsymbol{B}$ maps the wheel and arm actuator torques
$\boldsymbol{\tau}=[\boldsymbol{\tau}_{\mathrm{W}}^\top,
\boldsymbol{\tau}_{\mathrm{A}}^\top]^\top$
to the corresponding generalized forces. Because
$\boldsymbol{q}_{\mathrm{A}}$ consists of relative arm joint angles,
$\boldsymbol{\tau}_{\mathrm{A}}$ acts only on the upper-body rows.

Partitioning~\eqref{eq:whole_body_dynamics} by the lower- and
upper-body configurations gives the 3-DoF lower-body equations
\begin{equation}
\label{eq:lower_body_dynamics}
\begin{aligned}
&\boldsymbol{M}_{\mathrm{LL}}(\boldsymbol{q})\ddot{\boldsymbol{q}}_{\mathrm{L}}
+
\boldsymbol{M}_{\mathrm{LA}}(\boldsymbol{q})\ddot{\boldsymbol{q}}_{\mathrm{A}} \\
&+
\boldsymbol{C}_{\mathrm{LL}}(\boldsymbol{q},\dot{\boldsymbol{q}})\dot{\boldsymbol{q}}_{\mathrm{L}}
+
\boldsymbol{C}_{\mathrm{LA}}(\boldsymbol{q},\dot{\boldsymbol{q}})\dot{\boldsymbol{q}}_{\mathrm{A}} \\
&+
\boldsymbol{g}_{\mathrm{L}}(\boldsymbol{q})
=
\boldsymbol{B}_{\mathrm{W}}\boldsymbol{\tau}_{\mathrm{W}},
\end{aligned}
\end{equation}
where the subscripts $\mathrm{LL}$ and $\mathrm{LA}$ denote the
corresponding matrix blocks,
$\boldsymbol{\tau}_{\mathrm{W}}=[\tau_{\mathrm{l}},\tau_{\mathrm{r}}]^\top$
contains the left and right wheel torques, and
$\boldsymbol{B}_{\mathrm{W}}\in\mathbb{R}^{3\times 2}$ reflects the underactuated nature of the wheeled bipedal base.

For any given arm configuration $\boldsymbol{q}_{\mathrm{A}}$, a
static-arm model is defined by setting
$\dot{\boldsymbol{q}}_{\mathrm{A}}=\boldsymbol{0}$ and
$\ddot{\boldsymbol{q}}_{\mathrm{A}}=\boldsymbol{0}$, while retaining
the arm configuration and its associated inertial and gravitational
effects. Let
\begin{equation}
\label{eq:frozen_arm_velocity_terms}
\boldsymbol{C}_{\mathrm{f}}(\boldsymbol{q},\dot{\boldsymbol{q}}_{\mathrm{L}})
=
\left.
\boldsymbol{C}_{\mathrm{LL}}(\boldsymbol{q},\dot{\boldsymbol{q}})
\right|_{\dot{\boldsymbol{q}}_{\mathrm{A}}=\boldsymbol{0}}.
\end{equation}
With $\boldsymbol{C}_{\mathrm{f}}$ defined as in~\eqref{eq:frozen_arm_velocity_terms},
the lower-body dynamics~\eqref{eq:lower_body_dynamics} can be
decomposed as
\begin{equation}
\label{eq:coupling_decomposition}
\begin{aligned}
&\boldsymbol{M}_{\mathrm{LL}}(\boldsymbol{q})\ddot{\boldsymbol{q}}_{\mathrm{L}}
+
\boldsymbol{C}_{\mathrm{f}}(\boldsymbol{q},\dot{\boldsymbol{q}}_{\mathrm{L}})\dot{\boldsymbol{q}}_{\mathrm{L}}
+
\boldsymbol{g}_{\mathrm{L}}(\boldsymbol{q}) \\
&+
\boldsymbol{c}_{\mathrm{A}}(\boldsymbol{q},\dot{\boldsymbol{q}},\ddot{\boldsymbol{q}}_{\mathrm{A}})
=
\boldsymbol{B}_{\mathrm{W}}\boldsymbol{\tau}_{\mathrm{W}},
\end{aligned}
\end{equation}
where the arm-induced dynamic coupling is
\begin{equation}
\label{eq:manipulation_induced_coupling}
\begin{aligned}
&\boldsymbol{c}_{\mathrm{A}}(\boldsymbol{q},\dot{\boldsymbol{q}},\ddot{\boldsymbol{q}}_{\mathrm{A}}) \\
&=
\boldsymbol{M}_{\mathrm{LA}}(\boldsymbol{q})\ddot{\boldsymbol{q}}_{\mathrm{A}}
+
\boldsymbol{C}_{\mathrm{LA}}(\boldsymbol{q},\dot{\boldsymbol{q}})\dot{\boldsymbol{q}}_{\mathrm{A}} \\
&\quad+
\Big[
\boldsymbol{C}_{\mathrm{LL}}(\boldsymbol{q},\dot{\boldsymbol{q}})
-
\boldsymbol{C}_{\mathrm{f}}(\boldsymbol{q},\dot{\boldsymbol{q}}_{\mathrm{L}})
\Big]\dot{\boldsymbol{q}}_{\mathrm{L}}.
\end{aligned}
\end{equation}

Equation~\eqref{eq:coupling_decomposition} separates the upper-body influence on the lower body into two distinct components:
\begin{itemize}
    \item \textbf{Static configuration-dependent effects:} The first three terms in~\eqref{eq:coupling_decomposition} describe the lower-body dynamics with the arm stationary at $\boldsymbol{q}_{\mathrm{A}}$. Variations in $\boldsymbol{q}_{\mathrm{A}}$ alter $\boldsymbol{M}_{\mathrm{LL}}(\boldsymbol{q})$, $\boldsymbol{C}_{\mathrm{f}}(\boldsymbol{q},\dot{\boldsymbol{q}}_{\mathrm{L}})$, and $\boldsymbol{g}_{\mathrm{L}}(\boldsymbol{q})$. The dominant static effect is the gravitational offset, characterized by the static equilibrium pitch $\theta_{\mathrm{eq}}(\boldsymbol{q}_{\mathrm{A}})$ satisfying $\boldsymbol{g}_{\mathrm{L}}(\boldsymbol{q})=\boldsymbol{0}$ (where the whole-body center of mass (CoM) lies directly above the wheel axle). Updating the desired pitch online to $\theta_{\mathrm{eq}}(\boldsymbol{q}_{\mathrm{A}})$ using the whole-body model absorbs this gravitational offset.
    \item \textbf{Arm-induced dynamic coupling:} The term $\boldsymbol{c}_{\mathrm{A}}$ in~\eqref{eq:manipulation_induced_coupling} captures the inertial effects of arm acceleration and velocity-dependent interactions between the upper and lower bodies. It vanishes whenever the arm is stationary ($\boldsymbol{c}_{\mathrm{A}}=\boldsymbol{0}$) and provides the explicit target for wheel-torque compensation, which CRL isolates via a matched arm-static reference replica (\mbox{Sec.~\ref{sec:method_cf}}).
\end{itemize}

\subsection{Problem Formulation}
\label{sec:problem}
The decomposed dynamics allow independent design and validation of a nominal manipulation controller for the arm and a nominal locomotion controller for the base with a static or quasi-static arm. However, uncompensated dynamic coupling alters the nominal locomotion response and consequently degrades world-frame EE tracking, especially during rapid arm motion.

Therefore, the problem addressed in this work is to design a
wheel-torque compensation policy that handles arm-induced dynamic coupling for accurate loco-manipulation, preserves the original nominal controller designs and their validated performance, and can be reused across different nominal locomotion controllers without redesign or retraining. The applied wheel torques are expressed as
\begin{equation}
\label{eq:wheel_torque_compensation}
\boldsymbol{\tau}_{\mathrm{W}}(t)
=
\boldsymbol{\tau}_{\mathrm{W}}^{\mathrm{nom}}(t)
+
\boldsymbol{\tau}_{\mathrm{W}}^{\mathrm{c}}(t),
\end{equation}
where $\boldsymbol{\tau}_{\mathrm{W}}^{\mathrm{nom}}$ denotes the
wheel torques generated by a given nominal locomotion controller
(e.g., an MPC or LQR controller) and $\boldsymbol{\tau}_{\mathrm{W}}^{\mathrm{c}}$
is the compensation to be designed. Compensation acts exclusively
through the wheel torques without modifying the prescribed arm and leg
joint commands or the desired locomotion commands.

\section{Counterfactual Residual Learning for Dynamic Coupling}

\begin{figure*}[t]
    \centering
    \includegraphics[width=\textwidth]{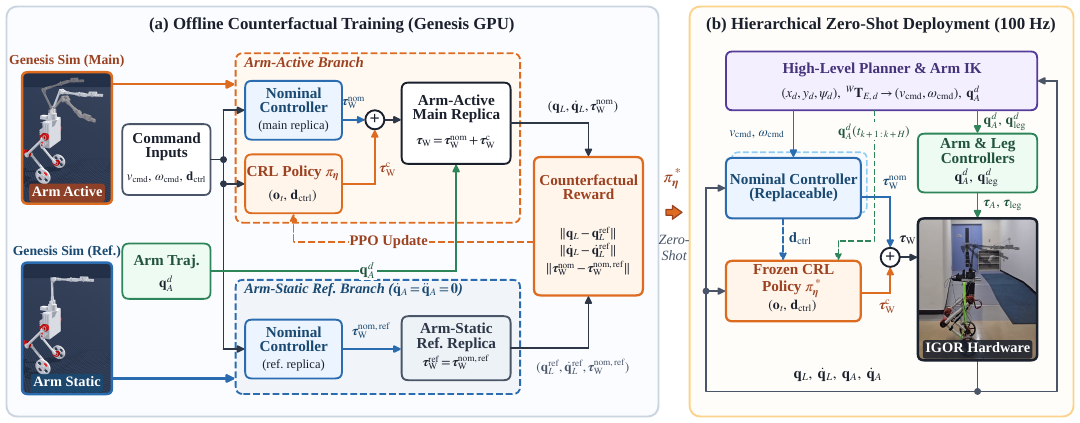}
    \caption{Overview of the CRL framework. (a)~Offline training aligns an arm-active main replica with a matched arm-static reference replica to learn $\pi_{\boldsymbol{\eta}}$. (b)~During deployment at $100\,\mathrm{Hz}$, the frozen policy $\pi_{\boldsymbol{\eta}}^*$ augments a replaceable nominal locomotion controller with wheel-only residual torques $\boldsymbol{\tau}_{\mathrm{W}}^{\mathrm{c}}$, leaving planned arm and leg commands $(\boldsymbol{q}_{\mathrm{A}}^d, \boldsymbol{q}_{\mathrm{leg}}^d)$ unmodified. The two nominal controllers in (a) are identical copies of the same sampled controller, one per replica; (b) runs a single instance of it on the robot.}
    \label{fig:method_overview}
\end{figure*}

In this section, we first present the counterfactual training formulation (Sec.~\ref{sec:method_cf}), then detail the reward design (Sec.~\ref{sec:method_reward}), and finally describe the training implementation (Sec.~\ref{sec:method_impl}). Fig.~\ref{fig:method_overview} illustrates the hierarchical CRL framework from offline counterfactual training in Genesis (Fig.~\ref{fig:method_overview}(a)) to zero-shot $100\,\mathrm{Hz}$ deployment across replaceable nominal locomotion controllers (Fig.~\ref{fig:method_overview}(b)). 

\subsection{Counterfactual Training Framework}
\label{sec:method_cf}
Conventional residual RL driven by task-tracking rewards penalizes all deviations from the task commands, conflating arm-induced coupling with the nominal controller's own tracking errors and binding the policy to the training controller.

To direct residual learning toward arm-induced dynamic coupling, two matched simulation replicas are constructed with identical robot parameters, initial states (including the same initial arm configuration), locomotion commands, and nominal locomotion controllers.

\begin{itemize}
    \item \textbf{Arm-active main replica:} The robot executes the prescribed locomotion and manipulation tasks with residual corrections added to the nominal wheel torques, while the arm and leg joints continue to track their prescribed commands.
    \item \textbf{Arm-static reference replica:} The arm remains stationary at the same initial configuration as the main replica, with zero
    joint velocities and accelerations. The robot executes the same
    locomotion task using only the nominal controller, without residual compensation.
\end{itemize}

The reference replica thus provides the nominal closed-loop response
without arm motion under matched conditions. Denoting the lower-body
motion responses of the main and reference replicas by
$\boldsymbol{y}(t)$ and $\boldsymbol{y}^{\mathrm{ref}}(t)$,
respectively, the paired response error is defined as
\begin{equation}
\label{eq:counterfactual_response_error}
\boldsymbol{e}_{\mathrm{cf}}(t)
=
\boldsymbol{y}(t)
-
\boldsymbol{y}^{\mathrm{ref}}(t).
\end{equation}

Note that whereas the static-arm model in Sec.~\ref{sec:dynamics} fixes the arm at the instantaneous pose $\boldsymbol{q}_{\mathrm{A}}(t)$, the training reference replica holds the arm stationary at $\boldsymbol{q}_{\mathrm{A}}(0)$ so that the reference rollout remains physically consistent without kinematic teleportation of the arm. In each replica, updating the desired pitch to $\theta_{\mathrm{eq}}(\boldsymbol{q}_{\mathrm{A}})$ from Sec.~\ref{sec:dynamics} ($\theta_{\mathrm{eq}}(\boldsymbol{q}_{\mathrm{A}}(t))$ in the main replica and $\theta_{\mathrm{eq}}(\boldsymbol{q}_{\mathrm{A}}(0))$ in the reference replica) absorbs static gravitational offsets analytically, ensuring that $\boldsymbol{e}_{\mathrm{cf}}(t)$ is dominated by arm-induced dynamic coupling $\boldsymbol{c}_{\mathrm{A}}$. With this equilibrium pitch update, the velocity, pitch, and yaw-rate responses of the nominal MPC (Sec.~\ref{sec:exp_setup}) across $10$ static arm postures under identical straight and turning commands in MuJoCo deviate from those at $\boldsymbol{q}_{\mathrm{A}}(0)$ by at most $3.1\,\mathrm{mm/s}$, $0.03^\circ$, and $0.11\,\mathrm{deg/s}$, respectively, confirming that static configuration-dependent effects are negligible in all three lower-body DoFs. This pitch update is retained in all simulation and hardware experiments.

Because the nominal controller's inherent tracking characteristics are already captured in $\boldsymbol{y}^{\mathrm{ref}}(t)$, minimizing the paired response error $\boldsymbol{e}_{\mathrm{cf}}(t)$ targets only the additional arm-induced dynamic effects while preserving the nominal locomotion response during manipulation.

Moreover, when a different nominal locomotion controller is connected,
both replicas employ that controller and the counterfactual reference
$\boldsymbol{y}^{\mathrm{ref}}(t)$ adapts accordingly, while the
paired learning objective remains unchanged. During training, each
replica pair samples a shared nominal controller from a diverse
controller bank and provides an explicit controller descriptor to the
policy. This reduces reliance on any single nominal controller and
supports controller-conditioned reuse across unseen nominal
controllers without retraining.

\subsection{Reward Design}
\label{sec:method_reward}
Based on the counterfactual paired response error defined in
Sec.~\ref{sec:method_cf}, the step reward combines paired locomotion tracking,
pitch stability, nominal-torque preservation, and safety penalties:
\begin{equation}
\label{eq:total_reward}
\begin{aligned}
    r ={}&
    -w_v|e_v|-w_\omega|e_\omega|
    -w_p|e_p|-w_\psi|e_\psi|\\
    &-w_\theta e_\theta^2
    -w_{\theta,\mathrm{dyn}}e_{\theta,\mathrm{dyn}}^2
    +\lambda_{\mathrm{nom}}r_{\mathrm{nom}}\\
    &-w_{\mathrm{sat}}\ell_{\mathrm{sat}}
    -C_{\mathrm{fall}}\mathbb{I}_{\mathrm{fall}}.
\end{aligned}
\end{equation}
Here, $e_v$, $e_\omega$, $e_p$, and $e_\psi$ denote the paired errors
between the main and matched reference replicas in base forward velocity $v$,
yaw rate, longitudinal travel distance, and yaw angle, respectively. Base velocity, rather than CoM velocity, is used in the reward to avoid interference from arm-induced pitch sway.
Including the displacement and yaw terms $e_p$ and $e_\psi$ penalizes
accumulated drift and discourages deferring errors into the
post-motion recovery phase. The terms $e_\theta$ and $e_{\theta,\mathrm{dyn}}$ represent the paired pitch offset and dynamic pitch fluctuation after accounting for the static equilibrium pitch $\theta_{\mathrm{eq}}(\boldsymbol{q}_{\mathrm{A}})$ caused by the configuration-dependent CoM shift. Penalizing these two terms suppresses arm-induced longitudinal oscillations.

In addition, optimizing motion errors alone can still allow
unnecessary torque cancellation between the residual policy and the
nominal controller. We therefore include an auxiliary nominal-torque
preservation term,
\begin{equation}
\label{eq:nominal_preservation_reward}
    r_{\mathrm{nom}}
    =
    -\left\|
    \boldsymbol{\tau}_{\mathrm{W}}^{\mathrm{nom}}
    -
    \boldsymbol{\tau}_{\mathrm{W}}^{\mathrm{nom,ref}}
    \right\|_1,
\end{equation}
where $\boldsymbol{\tau}_{\mathrm{W}}^{\mathrm{nom}}$ and
$\boldsymbol{\tau}_{\mathrm{W}}^{\mathrm{nom,ref}}$ are the nominal
wheel torques in the main and reference replicas, respectively. Unlike
direct residual-magnitude regularization, $r_{\mathrm{nom}}$ penalizes
deviations of the nominal controller output from the arm-static
reference, permitting necessary coupling compensation while
discouraging unnecessary antagonism between the nominal and residual
torques. Finally, $\ell_{\mathrm{sat}}$ and $\mathbb{I}_{\mathrm{fall}}$
penalize nominal wheel torques approaching saturation and falls,
respectively, while the combined wheel torque $\boldsymbol{\tau}_{\mathrm{W}}$ is clipped to the actuator limits. Normalization scales are absorbed into the corresponding
weights.

\subsection{Residual Policy and Training}
\label{sec:method_impl}
The residual policy $\pi_{\boldsymbol{\eta}}$ is parameterized by a dual-head neural network.
Its observation $\boldsymbol{o}_t$ comprises the base motion state; the positions and velocities of the first three coupling-dominant arm joints (waist, shoulder, and elbow); the current and $1\,\mathrm{s}$ previewed arm joint commands; the base velocity commands and accumulated displacement targets; and the current nominal wheel torques. It also includes an explicit controller descriptor $\boldsymbol{d}_{\mathrm{ctrl}}$, which encodes the equivalent linear state-feedback gains (longitudinal, pitch, and yaw), the slew gains on the previous torque, and the velocity and yaw-rate feedforward gains of the connected nominal locomotion controller. The counterfactual reference state is used solely during training and is not provided to the policy.

The two independent network heads output common-mode and
differential-mode compensation torques:
\begin{equation}
\label{eq:residual_policy}
\boldsymbol{\tau}_{\mathrm{W},t}^{\mathrm{c}}
= \boldsymbol{B}_{\mathrm{c}}\boldsymbol{\mu}_{\boldsymbol{\eta}}(\boldsymbol{o}_t)
= \begin{bmatrix} 1 & -1 \\ 1 & 1 \end{bmatrix}
  \begin{bmatrix} u_{\mathrm{cm},t} \\ u_{\mathrm{df},t} \end{bmatrix},
\end{equation}
where $\boldsymbol{\mu}_{\boldsymbol{\eta}}(\boldsymbol{o}_t)=[u_{\mathrm{cm},t}, u_{\mathrm{df},t}]^\top$ is the mean action of $\pi_{\boldsymbol{\eta}}$, $\boldsymbol{\eta}$ denotes the network parameters, and $\boldsymbol{B}_{\mathrm{c}}$ maps the common-mode and differential-mode outputs to left and right wheel residual torques.

Training proceeds in two stages to ensure safety and stable convergence. First, we warm-start the policy over a diverse bank of nominal locomotion controllers via Dataset Aggregation (DAgger)~\cite{ross2011dagger}, querying a model-based optimization teacher that is too computationally expensive for online use to mitigate distribution mismatch and obtain a physically informed initialization. Second, the initialized policy is refined with proximal policy optimization (PPO)~\cite{schulman2017ppo} on the paired reward~\eqref{eq:total_reward} under a five-level curriculum (progressively scaling arm swing amplitude, base velocity, and domain randomization over wheel rotor inertia, damping, and ground friction), optimizing both output heads jointly.

At deployment, the policy runs deterministically without the teacher or reference replica, supplying only wheel-torque corrections while the nominal locomotion and manipulation controllers operate independently. When the policy is paired with an unseen nominal locomotion controller, only $\boldsymbol{d}_{\mathrm{ctrl}}$ is updated, while network weights and input normalization stay frozen.

\begin{table*}[t]
    \centering
    \caption{Overall $36$-Case Quantitative Comparison in Independent MuJoCo Simulation (Mean $\pm$ SD)}
    \label{tab:main_mujoco}
    \setlength{\tabcolsep}{2.5pt}
    \renewcommand{\arraystretch}{1.05}
    \begin{tabular*}{\textwidth}{@{\extracolsep{\fill}}l ccccccc}
        \toprule
        Metric & Nominal MPC & MPC + FF & WB-RL & \textbf{CRL (Ours)} & vs.\ Nom.\ MPC & vs.\ MPC + FF & vs.\ WB-RL \\
        \midrule
        CoM vel.\ RMSE ($\mathrm{mm/s}$) & 19.0\,$\pm$\,10.5 & 9.9\,$\pm$\,4.8 & 13.1\,$\pm$\,4.1 & \textbf{2.8\,$\pm$\,1.5} & $-$85.3\% & $-$71.8\% & $-$78.7\% \\
        World EE RMSE ($\mathrm{mm}$) & 12.8\,$\pm$\,5.3 & 7.0\,$\pm$\,2.6 & 46.7\,$\pm$\,16.7 & \textbf{5.3\,$\pm$\,2.3} & $-$58.9\% & $-$24.3\% & $-$88.7\% \\
        Balance rate RMS ($\mathrm{deg/s}$) & 0.75\,$\pm$\,0.53 & 0.37\,$\pm$\,0.26 & 1.01\,$\pm$\,0.42 & \textbf{0.17\,$\pm$\,0.14} & $-$77.8\% & $-$55.0\% & $-$83.5\% \\
        Torque-rate RMS ($\mathrm{N\cdot m/s}$) & 0.205\,$\pm$\,0.153 & 0.127\,$\pm$\,0.090 & 13.306\,$\pm$\,1.408 & \textbf{0.074\,$\pm$\,0.062} & $-$63.8\% & $-$41.6\% & $-$99.4\% \\
        \bottomrule
    \end{tabular*}
\end{table*}

\begin{figure*}[t]
    \centering
    \includegraphics[width=\textwidth]{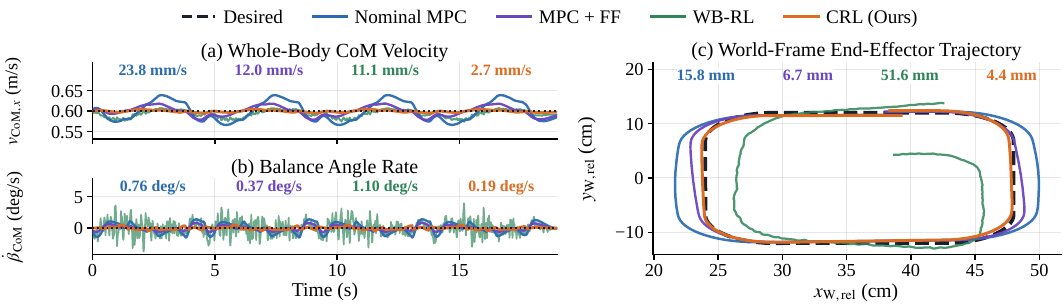}
    \caption{Representative CoM velocity, balance angle rate, and single-cycle world-frame EE trajectory (relative to commanded base travel) on the high-amplitude Rounded Square task at $0.6\,\mathrm{m/s}$ in MuJoCo. Numbers above each panel denote the RMSE (RMS for $\dot{\beta}_{\mathrm{CoM}}$) of each method.}
    \label{fig:main_3x3}
\end{figure*}

\section{Simulation and Experimental Results}

After training in Genesis, we evaluate CRL in an independent MuJoCo simulator before deploying it zero-shot on IGOR. Following the setup (Sec.~\ref{sec:exp_setup}), we compare CRL with Nominal MPC and the end-to-end WB-RL (Sec.~\ref{sec:exp_main_comparison}) and with conventional residual learning (TRL), including zero-shot cross-controller reuse (Sec.~\ref{sec:exp_ablation}), and validate it on hardware (Sec.~\ref{sec:exp_hardware}).

\subsection{Experimental Setup}
\label{sec:exp_setup}

All simulation and hardware experiments are conducted on the $14.0\,\mathrm{kg}$ wheeled bipedal robot IGOR, which has two actuated wheels, symmetric hip-knee legs, and a chassis-mounted 6-DoF WidowX-250S manipulator.

The residual policy training is conducted in Genesis using $8192$ GPU-parallel simulation environments at a control frequency of $100\,\mathrm{Hz}$. Training follows a five-level curriculum, and the residual policy adds wheel-torque corrections to nominal MPC controllers with different random control gains based on the wheeled-inverted-pendulum dynamic model. To assess robustness to simulator-specific artifacts, the frozen policy is evaluated zero-shot in an independent MuJoCo simulator sharing the same robot model and actuation limits, and subsequently deployed zero-shot on IGOR at $100\,\mathrm{Hz}$ using only an onboard inertial measurement unit and the wheel, leg, and arm joint encoders. For comparison, the four baselines are: (i) \emph{Nominal MPC}, a linear wheeled-inverted-pendulum MPC equipped with the same online desired pitch update $\theta_{\mathrm{eq}}(\boldsymbol{q}_{\mathrm{A}})$; (ii) \emph{MPC + FF}, Nominal MPC plus exact-model feedforward of the planned arm motion (inverse-dynamics torque and momentum command correction); (iii) \emph{Whole-Body RL (WB-RL)}, which trains the full control stack end to end as an arm-constrained PPO policy~\cite{wang2024arm} trained in Isaac Gym under the same robot model and actuation limits to jointly command wheels and arm; and (iv) \emph{Task-Reward Residual Learning (TRL)}, a conventional residual RL baseline~\mbox{\cite{johannink2019residual,silver2018residual}} that uses the task commands, instead of the arm-static reference replica, as the reference in \eqref{eq:total_reward}.

\subsection{Loco-Manipulation Performance}
\label{sec:exp_main_comparison}

We first benchmark CRL against Nominal MPC, MPC + FF, and WB-RL across $36$ MuJoCo test conditions. The benchmark combines three world-frame EE geometries (\emph{Rounded Square} in $x\text{--}y$, \emph{Figure-Eight} in $x\text{--}y\text{--}z$, and \emph{Vertical Circle} in $x\text{--}z$) with three arm amplitude scales (low, medium, high) and four base velocities ($0.0$, $0.3$, $0.6$, and $0.9\,\mathrm{m/s}$).
All four controllers complete every case without falling.
We evaluate unfiltered signals over the active manipulation window using four metrics: CoM velocity root-mean-square error (RMSE) with respect to $v_{\mathrm{cmd}}$, single-cycle world-frame EE RMSE, CoM balance angle rate root-mean-square (RMS), and wheel-torque-rate RMS. Because the equilibrium posture varies with arm configuration, balance is measured by $\beta_{\mathrm{CoM}}$, the sagittal inclination of the wheel-to-CoM vector, not by body pitch $\theta$.

Fig.~\ref{fig:main_3x3} illustrates the representative high-amplitude Rounded Square task at $0.6\,\mathrm{m/s}$, and Table~\ref{tab:main_mujoco} summarizes the mean $\pm$ standard deviation (SD) across all $36$ benchmark cases. Consistent with the representative trajectory, CRL outperforms all three baselines in all $36$ cases, yielding the lowest CoM velocity RMSE, world-frame EE RMSE, and CoM balance angle rate. Moreover, CRL yields the smoothest wheel actuation, reducing torque-rate variations relative to Nominal MPC while avoiding the high-frequency oscillations observed in WB-RL. Even with exact-model feedforward, MPC + FF lowers CoM velocity RMSE by only $48.0\%$.

\subsection{Comparison with TRL: Learning and Cross-Controller Reuse}
\label{sec:exp_ablation}

\begin{figure*}[t]
    \centering
    \includegraphics[width=\textwidth]{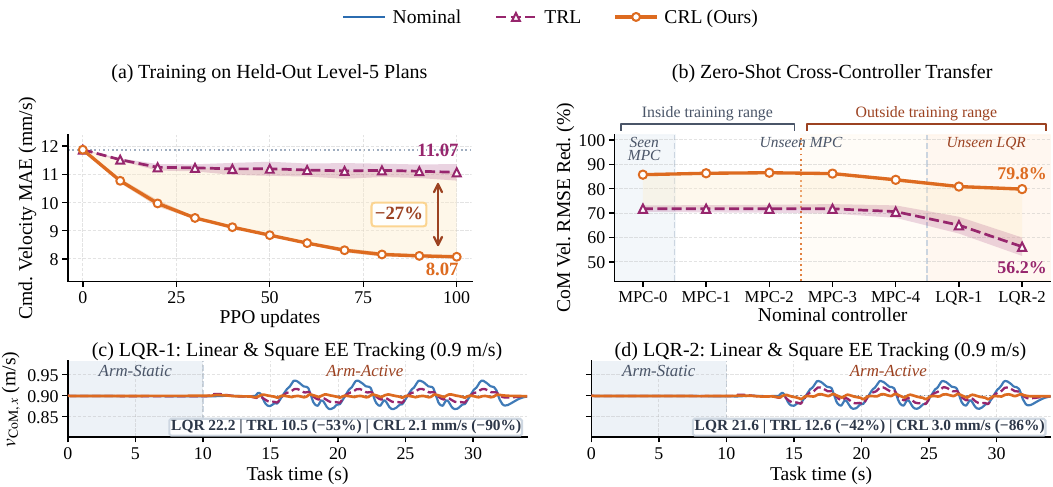}
    \caption{CRL vs.~TRL from the same DAgger initialization (three seeds; shaded: $\pm1$ SD). (a)~Commanded-velocity MAE on the Level-5 held-out suite. (b)~Zero-shot CoM velocity RMSE reduction on the $36$-case MuJoCo benchmark; MPC-1 to MPC-4 progressively reduce the torque-rate weight of MPC-0. (c)--(d)~Square EE tracking at $0.9\,\mathrm{m/s}$ under LQR-1 and LQR-2.}
    \label{fig:crl_vs_trl}
\end{figure*}

\begin{figure*}[t]
    \centering
    \includegraphics[width=\textwidth]{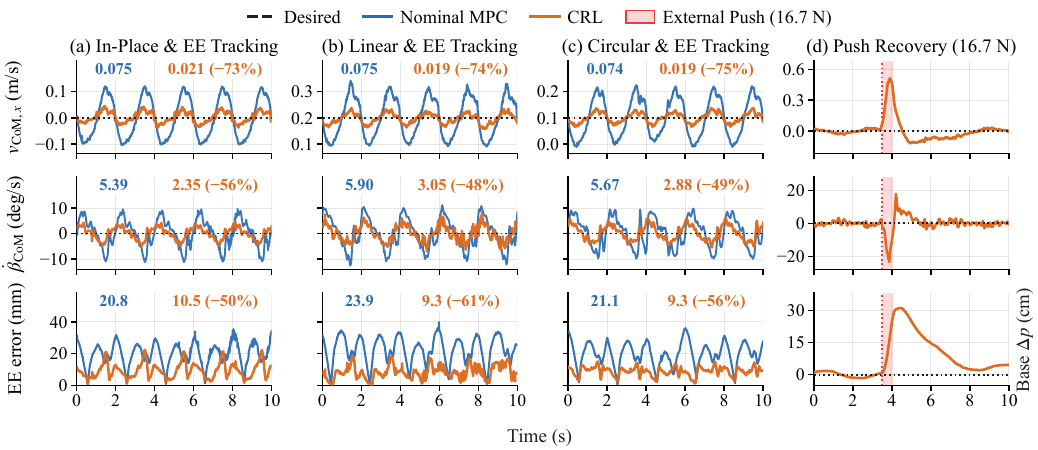}
    \caption{Zero-shot hardware validation on IGOR ($100\,\mathrm{Hz}$ unfiltered onboard telemetry during fast EE trajectory tracking). (a)--(c)~Nominal MPC vs.\ CRL across in-place ($0.0\,\mathrm{m/s}$), linear ($0.2\,\mathrm{m/s}$), and circular ($0.1\,\mathrm{m/s}$, $R=0.5\,\mathrm{m}$) locomotion. (d)~CRL recovery from an unseen $16.7\,\mathrm{N}$ peak external push.}
    \label{fig:hw_3x3}
\end{figure*}

\textbf{Learning performance:} We compare CRL with TRL over $100$ PPO updates across three random seeds on the fixed Level-5 held-out dynamic validation suite, starting from the same DAgger initialization (MAE $11.87\,\mathrm{mm/s}$). Whereas TRL conflates nominal-controller tracking errors with arm-induced dynamic coupling, CRL isolates the latter. To avoid metric bias toward counterfactual training, Fig.~\ref{fig:crl_vs_trl}(a) evaluates the \emph{base commanded-velocity mean absolute error (MAE)}, $|v - v_{\mathrm{cmd}}|$, which is TRL's own optimization objective. Across the three seeds, TRL improves only marginally on the shared initialization ($11.07\pm0.29\,\mathrm{mm/s}$, $-6.8\%$). In contrast, CRL steadily reduces the MAE to $8.07\pm0.05\,\mathrm{mm/s}$ ($-32.0\%$ from initialization; $27.1\%$ lower than TRL with over $5\times$ lower seed-to-seed SD) and also achieves a $30.0\%$ lower paired counterfactual MAE ($6.99\pm0.05$ vs.\ $9.99\pm0.29\,\mathrm{mm/s}$).

\textbf{Cross-controller reuse:} We deploy the frozen policy zero-shot (updating only the controller descriptor $\boldsymbol{d}_{\mathrm{ctrl}}$) across six unseen nominal controllers on the same $36$-case MuJoCo benchmark, generated along a single axis away from the training-bank MPC (MPC-0): four MPC controllers with progressively smaller torque-rate weights (MPC-1 to MPC-4; MPC-1/2 inside and MPC-3/4 outside the training gain range) and two infinite-horizon LQR controllers (LQR-1 and LQR-2), which lack torque-rate memory and lie outside the training range. The frozen policy completes all conditions without falling and consistently reduces CoM velocity RMSE across both the unseen MPC and LQR controllers ($-79\%$ to $-87\%$, averaging $-83.8\%$ across the six unseen controllers), achieving reductions comparable to that of the training-bank MPC-0 ($-85.3\%$). For a direct comparison with TRL, Fig.~\ref{fig:crl_vs_trl}(b) evaluates both methods after $100$ PPO updates (three seeds): CRL maintains $79.8\%$--$86.5\%$ reductions across all seven controllers ($0.93$ retention relative to MPC-0 even at LQR-2), whereas TRL is lower throughout and degrades outside the training range from $71.8\%$ to $56.2\%$ ($0.78$ retention). Figs.~\ref{fig:crl_vs_trl}(c)--(d) show that, under LQR-1 and LQR-2 at $0.9\,\mathrm{m/s}$, CRL suppresses the arm-induced velocity oscillations that TRL only partially reduces.

\subsection{Zero-Shot Hardware Experiments}
\label{sec:exp_hardware}

We deploy the frozen Genesis-trained CRL policy zero-shot at $100\,\mathrm{Hz}$ on IGOR's onboard C++ control stack, augmenting the hardware nominal MPC with wheel-torque corrections. On hardware, the world-frame EE RMSE is computed relative to commanded base travel, using the onboard base-state estimate and arm forward kinematics. To quantitatively evaluate sim-to-real compensation under identical hardware conditions (same EE trajectories, speeds, and floor), Figs.~\ref{fig:hw_3x3}(a)--(c) compare Nominal MPC and CRL across three locomotion modes with fast EE tracking: in-place balancing ($v_{\mathrm{cmd}} = 0.0\,\mathrm{m/s}$), linear locomotion ($v_{\mathrm{cmd}} = 0.2\,\mathrm{m/s}$), and circular turning ($v_{\mathrm{cmd}} = 0.1\,\mathrm{m/s}$, $R = 0.5\,\mathrm{m}$). Across all three modes, CRL consistently reduces CoM velocity RMSE by $73\%$--$75\%$, balance angle rate RMS by $48\%$--$56\%$, and world-frame EE RMSE by $50\%$--$61\%$.

To evaluate robustness to external disturbances, which are never applied during training, Fig.~\ref{fig:hw_3x3}(d) shows the $100\,\mathrm{Hz}$ onboard telemetry during the unseen $16.7\,\mathrm{N}$ peak external push in Fig.~\ref{fig:hardware_tasks}(c), applied during fast figure-eight EE trajectory tracking. Despite a $+0.51\,\mathrm{m/s}$ velocity spike, a $23.5\,\mathrm{deg/s}$ balance-angle-rate peak, and a $+31.1\,\mathrm{cm}$ base displacement, IGOR recovers within ${\sim}2.5\,\mathrm{s}$ to post-push CoM velocity and balance-angle-rate RMS errors of $0.021\,\mathrm{m/s}$ and $1.04\,\mathrm{deg/s}$, while the base settles within $3.3\,\mathrm{cm}$ of its pre-push position without interrupting arm motion. Beyond periodic tracking and push recovery, Figs.~\ref{fig:hardware_tasks}(d)--(e) further provide qualitative real-world demonstrations of zero-shot approach, pick-and-place, and non-stop pick-transport-place (see accompanying video). The cubes are lightweight, so these demonstrations evaluate arm-induced coupling compensation rather than payload dynamics.

\section{Conclusion}
\label{sec:conclusion}

This paper presented CRL, a hierarchical control framework for wheeled bipedal robots that compensates for arm-induced dynamic coupling solely through learned residual wheel torques without modifying prescribed arm or leg joint commands.
By aligning an arm-active main replica with a matched arm-static reference replica, the residual policy focuses on compensating dynamic coupling rather than nominal tracking errors, thereby accelerating policy optimization in our comparison and improving compensation accuracy while reducing dependence on a specific nominal controller. Independent zero-shot MuJoCo evaluations and hardware experiments on IGOR demonstrate improved locomotion tracking, balance stability, EE accuracy, and smoother actuation, as well as zero-shot policy reuse across unseen nominal controllers without retraining. Future work will extend CRL to varying leg postures, heavy, time-varying payloads, and external contact interactions.

\end{document}